\documentclass[10pt,twocolumn,letterpaper]{article}
\usepackage[margin=0.8in,columnsep=0.25in]{geometry}
\usepackage{times}
\usepackage{graphicx,amsmath,amssymb}
\usepackage{cuted,stfloats}
\usepackage{booktabs,tabularx,array}
\usepackage[table]{xcolor}
\usepackage[font=small,labelfont=bf,labelsep=period]{caption}
\usepackage[numbers,sort&compress]{natbib}
\definecolor{rleblue}{HTML}{24566F}
\definecolor{rlepale}{HTML}{EDF4F6}
\usepackage[breaklinks,colorlinks,allcolors=rleblue]{hyperref}
\date{}
\title{A Pilot of Robots' Last Exam}

\author{%
\begin{minipage}{\dimexpr\textwidth-2\tabcolsep\relax}
\centering
\normalfont\normalsize
\textbf{%
Yutao Ouyang$^{2*}$,
Jiajun Liu$^{4*}$,
Zonglin Di$^{1,3*}$,
Jiahao Zhao$^{11*}$,
Qineng Wang$^{5*}$,
Haozhe Lou$^{6*}$,
Zi Wang$^1$,
Zhen Wu$^7$, 
Jiatong Xia$^9$,
Chang Dong$^9$,
Lingqiao Liu$^9$,
Yuxin Zuo$^2$,
Jiankun Zhong$^2$,
Yinhe Wang$^{10}$,
Yiming Li$^{8}$,
Yiyou Sun$^1$,
Wenbo Zhang$^{9*\dagger}$,
Mengdi Xu$^{2}$,
Xiaoyu Huang$^{1*\dagger}$
}
\\[2mm]
$^{1}$UC Berkeley
$^{2}$Tsinghua University
$^{3}$UC Santa Cruz
$^{4}$Renmin University of China
$^{5}$Northwestern University
$^{6}$USC
$^{7}$Stanford University
$^{8}$ NYU 
$^{9}$Adelaide University
$^{10}$SCAD
$^{11}$Independent Researcher\\
$*$ Core Contributors, 
$\dagger$ Project Lead \\[9pt]
\href{https://robots-last-exam.com/}{\large\rmfamily\upshape robots-last-exam.com}
\end{minipage}%
}

\begin{document}
\maketitle
\begin{strip}
    \centering
    \begingroup
    \setlength{\unitlength}{\dimexpr\linewidth/1680\relax}
    \begin{picture}(0,0)%
        \put(25,334){\href{https://www.onetonline.org/link/details/35-3023.01}{\XeTeXLinkBox{\phantom{\rule{253\unitlength}{116\unitlength}}}}}%
        \put(1323,461){\href{https://github.com/Open-RUA/uni-robot-agent}{\XeTeXLinkBox{\phantom{\rule{166\unitlength}{25\unitlength}}}}}%
    \end{picture}%
    \includegraphics[width=\linewidth]{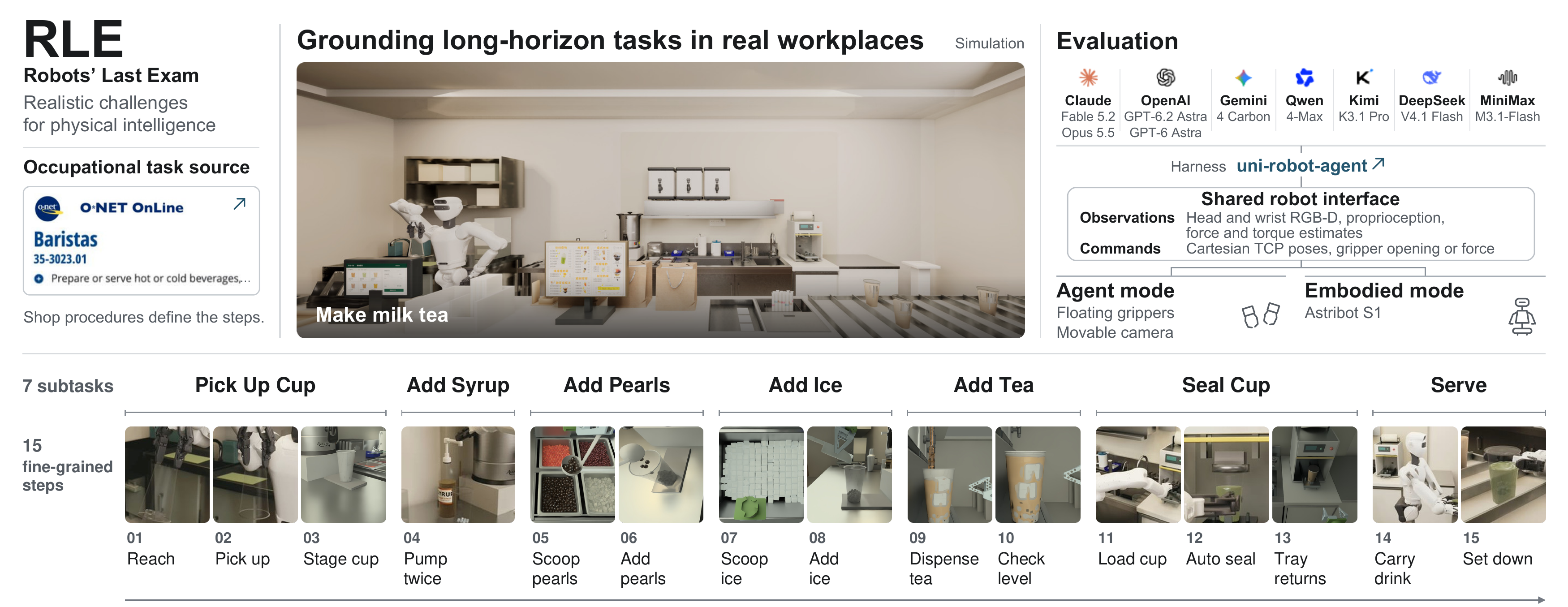}
    \endgroup
    \captionsetup{hypcap=false}
    \captionof{figure}{\textbf{Robots' Last Exam (RLE): An Occupationally Grounded Benchmark for Embodied AI.} An O*NET task statement and shop procedures ground the drink-making workflow. The 15 illustrative action frames follow the pearl black tea recipe and are grouped by seven subtask objectives. Each subtask is evaluated from its own prepared initial state using state-based success checks. Models use a shared robot interface in agent mode and embodied mode.}
    \label{fig:teaser}
\end{strip}

\begin{abstract}
Can a robot determine what a job requires, carry it out, and recognize when it is complete? We introduce Robots’ Last Exam (RLE), a simulation-based benchmark that tests whether frontier models can apply their knowledge of the physical world to complete workflows in realistic work environments. Even a simple task like making milk tea leaves much of the work implicit. A worker uses the recipe to determine how much tea and syrup to dispense and checks the drink before sealing it for pickup. A robot given the same order must use what it sees in the cup to decide when to move on.

RLE connects the physical dynamics of materials, tools, and devices with the logic of each workflow. Each subtask has physical prerequisites and a required outcome. The evolving workspace state therefore serves two purposes. It provides the signals a model needs to choose its next action, and it gives the benchmark a basis for verifying whether the job is complete. We evaluate nine models across eight of the ten pilot workplaces. The best model completes 5 of 16 workflows and 46 of 80 independently initialized subtasks in agent mode, while no model completes a workflow in embodied mode. We invite the community to extend the pilot into Robots’ World, a shared benchmark where developers can compare frontier models across a growing range of physical jobs and identify which workflows still pose difficulties before deployment on physical robots. The project website and leaderboard are available at \url{https://robots-last-exam.com/}.
\end{abstract}

\begin{figure*}[!t]
    \centering
    \includegraphics[width=\linewidth]{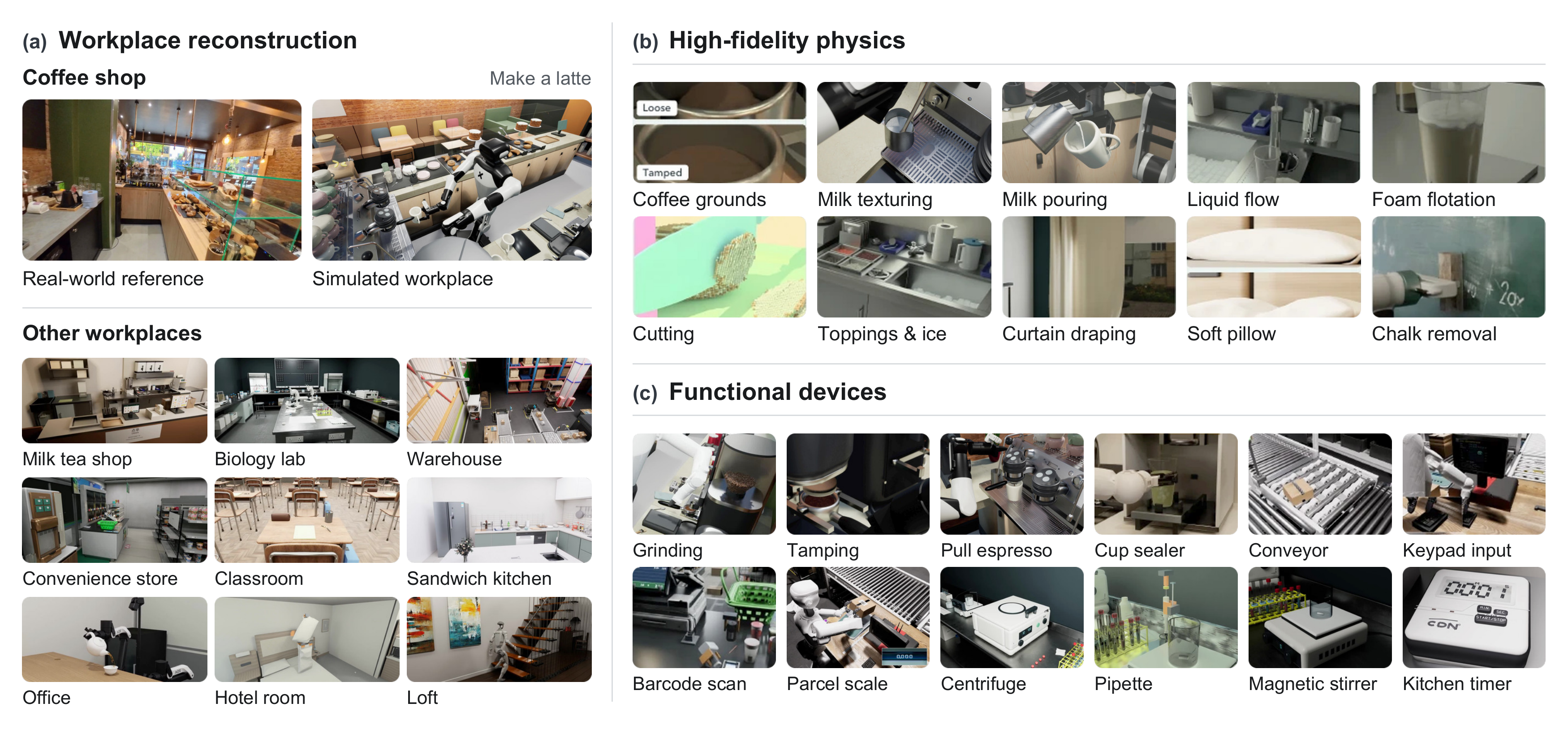}
    \caption{\textbf{Workplace reconstruction, physics, and functional devices in RLE.} (a) A coffee-shop example pairs a real-world reference with its simulated reconstruction. Nine additional workplaces span the rest of the pilot. (b) Material interactions include liquid flow, deformation, and contact. (c) Functional devices expose task-specific controls and observable feedback.}
    \label{fig:infra}
\end{figure*}

\section{Introduction}
\label{sec:intro}

Recent advances in foundation models and robotic agents have broadened the range of instructions robots can interpret and the repertoire of skills they can execute~\cite{pi07,gen15,dream1,gpt6astra,opus55}. In many physical jobs, however, instructions specify the desired outcome while leaving decisions about execution to the worker. A milk tea order, for example, identifies the drink to prepare. The worker must select the ingredients and equipment, carry out the recipe, and judge when the drink is ready to serve. If a dispenser delivers too little tea, the worker must detect the shortfall from the liquid level in the cup and correct it before sealing the drink. This raises a central question for physical intelligence. \emph{Can a robot infer what a job requires, carry it out, and verify from the physical result whether the job is complete?}

Current benchmarks built
around predefined manipulation goals~\cite{rlbench,libero} capture only
part of this process. Broader benchmarks cover full-length household
activities and composite kitchen tasks~\cite{li2023behavior,robocasa365},
but their scope leaves open how well models handle the equipment,
procedures, and completion criteria encountered across different
workplaces.

We introduce \textbf{Robots' Last Exam (RLE)}, a simulation-based
benchmark for evaluating frontier models on diverse workplace tasks.
Our real-to-sim approach starts from third-person videos of workers
performing real jobs (Fig.~\ref{fig:teaser}). We reconstruct the workspaces and equipment in
simulation and model the physical changes that guide a worker's next
decision, such as where residue remains after wiping or how much liquid
reaches a cup during pouring. By evaluating complete workflows under a
common protocol, RLE makes it possible to track progress across jobs
and identify where models struggle to select an operation, execute it,
or judge whether the result meets the task requirements.

Many robotics benchmarks evaluate individual manipulation subtasks, such as opening a drawer or placing an object in a container. RLBench, LIBERO, and RoboTwin use such tasks to study skill execution, transfer, and generalization~\cite{rlbench,libero,robotwin}. BEHAVIOR and RoboCasa365 broaden the scope of evaluation to long-horizon household activities and composite kitchen tasks~\cite{li2023behavior,robocasa365}. RLE evaluates complete tasks drawn from real workplaces. Given a job request, the agent must determine which operations are required and carry them out in a single continuous episode. The physical outcome of each operation constrains what the agent can do next, so it must inspect intermediate results, decide when to proceed, and correct deviations as they arise. We evaluate frontier models zero-shot by testing whether the finished work meets the observable requirements of the original request.

We construct RLE workflows from occupational resources, employee manuals, and recordings of workplace procedures. These sources guide both the task specification and the reconstruction of the workplace. They identify what the finished job must achieve, which operations depend on earlier outcomes, and which material interactions and device functions the environment must reproduce (Fig.~\ref{fig:infra}). We then use a task-driven real-to-sim pipeline with iterative agent--critic refinement to construct the corresponding scenes. Coupled physics solvers model the material interactions required by each task, while functional device models connect equipment operations to changes in the workspace. In this way, the procedure determines which aspects of the scene, task, physics, and equipment must be represented for the evaluation to be meaningful.

We evaluate nine frontier models across eight of the ten pilot workplaces. Independent subtasks test whether a model can carry out a stage from a prepared starting state. A complete workflow requires the model to establish those conditions through its own actions and deliver the finished job in a single episode. In \emph{agent mode}, Claude Fable 5.2 leads on both measures, solving 46 of 80 independent subtasks and completing 5 of 16 workflows. In \emph{embodied mode}, no model completes a workflow.

Our contributions are threefold.
\begin{enumerate}
    \item \textbf{Workflows grounded in occupational practice.}
    We translate workplace procedures into complete tasks with explicit subtask dependencies and physically verifiable completion criteria.

    \item \textbf{Task-driven workplace reconstruction.}
    We develop a real-to-sim pipeline that combines iterative agent--critic refinement, coupled physics solvers, and functional device models to reproduce the interactions required by each workflow.

    \item \textbf{A pilot benchmark and frontier-model evaluation.}
    We construct ten workplace scenes, provide two evaluation interfaces, and establish a leaderboard that pairs end-to-end outcomes with subtask-level analysis. Our evaluation of nine frontier models provides a baseline for comparing future models as the community expands RLE into \emph{Robots' World}.
\end{enumerate}

\section{Related Work}

Table~\ref{tab:rle-positioning} compares two complementary lines of robot policy benchmarks relevant to our work: policy evaluation in tabletop manipulation settings, and activity-centered evaluation for mobile manipulation tasks. Tabletop settings support fast, standardized comparisons. Mobile manipulation benchmarks capture a broader range of real-world demands at a higher simulation and evaluation cost.

\begin{table*}[!t]
\centering
\caption{\textbf{How robot policy benchmarks are built.} In the task-source column, \(\checkmark\) denotes tasks grounded in occupational sources, \(\sim\) denotes tasks drawn from other documented human activities or real-robot data, and \(\times\) denotes tasks defined for the benchmark. Parentheses in the object column indicate asset origin for task-specific functions. RLE combines Newton solvers with custom solvers for task-specific material interactions.}
\label{tab:rle-positioning}
\begingroup
\small
\setlength{\tabcolsep}{4pt}
\setlength{\fboxsep}{0pt}
\renewcommand{\arraystretch}{1.18}
\definecolor{rleMatrixFull}{HTML}{E4EFEB}
\definecolor{rleMatrixPartial}{HTML}{F7EEDC}
\definecolor{rleMatrixNone}{HTML}{F2E8E6}
\definecolor{rleMatrixFullInk}{HTML}{265E4F}
\definecolor{rleMatrixPartialInk}{HTML}{79501B}
\definecolor{rleMatrixNoneInk}{HTML}{794642}
\newcommand{\rleStatus}[2]{\colorbox{rleMatrix#1}{\makebox[12pt][c]{\rule[-2.2pt]{0pt}{10pt}\textcolor{rleMatrix#1Ink}{\ensuremath{#2}}}}}
\newcommand{\rleFull}[1]{\rleStatus{Full}{\checkmark}\nobreak\hspace{3pt}#1}
\newcommand{\rlePartial}[1]{\rleStatus{Partial}{\sim}\nobreak\hspace{3pt}#1}
\newcommand{\rleNone}[1]{\rleStatus{None}{\times}\nobreak\hspace{3pt}#1}
\begin{tabularx}{\textwidth}{@{}l *{3}{>{\raggedright\arraybackslash}X} l@{}}
\toprule
\textbf{Benchmark} & \textbf{Task source} & \textbf{Object functionality} & \textbf{Scene construction} & \textbf{Physics engine} \\
\midrule
\multicolumn{5}{@{}l}{\textit{Tabletop manipulation}} \\
Meta-World~\cite{metaworld} & \rleNone{Designed tasks} & \rlePartial{Articulated} & \rleNone{Prebuilt} & MuJoCo \\
RLBench~\cite{rlbench} & \rleNone{Designed tasks} & \rleFull{Functional (prebuilt)} & \rleNone{Prebuilt} & Bullet / ODE \\
CALVIN~\cite{calvin} & \rleNone{Play data and labels} & \rleFull{Functional (prebuilt)} & \rleNone{Prebuilt} & PyBullet \\
LIBERO~\cite{libero} & \rlePartial{Ego4D templates} & \rlePartial{Articulated} & \rleNone{Prebuilt} & MuJoCo \\
SimplerEnv~\cite{simpler} & \rlePartial{Real-robot tasks} & \rlePartial{Articulated} & \rlePartial{Prebuilt\newline(image-matched)} & PhysX \\
RoboDojo~\cite{robodojo} & \rleNone{Capability tests} & \rleFull{Functional (prebuilt)} & \rleNone{Prebuilt} & PhysX \\
\addlinespace[3pt]
\multicolumn{5}{@{}l}{\textit{Everyday activities}} \\
ALFRED~\cite{shridhar2020alfred} & \rleNone{Household templates} & \rleFull{Functional (prebuilt)} & \rleNone{Prebuilt} & PhysX \\
VirtualHome~\cite{puig2018virtualhome} & \rlePartial{Crowd-elicited activities} & \rleFull{Functional (prebuilt)} & \rleNone{Prebuilt\newline(web-sourced homes)} & PhysX + symbolic \\
Habitat 2.0~\cite{szot2021habitat} & \rleNone{Rearrangement goals} & \rlePartial{Articulated} & \rlePartial{Prebuilt + reconstructed} & Bullet \\
TDW Transport~\cite{gan2021tdwtransport} & \rleNone{Transport goals} & \rleNone{Basic manipulation} & \rleNone{Prebuilt} & PhysX \\
ManiSkill~\cite{mu2021maniskill} & \rleNone{Designed tasks} & \rlePartial{Articulated} & \rleNone{Prebuilt} & PhysX \\
BEHAVIOR-1K~\cite{li2023behavior} & \rlePartial{Surveys + WikiHow} & \rleFull{Functional (prebuilt)} & \rlePartial{Prebuilt + reconstructed} & PhysX 5 \\
RoboCasa365~\cite{robocasa365} & \rleNone{Activity blueprints} & \rleFull{Functional (prebuilt)} & \rlePartial{Reconstructed (layouts)} & MuJoCo \\
\midrule
\textbf{RLE (ours)} & \rleFull{\textbf{O*NET + procedures}} & \rleFull{\textbf{Functional}\newline(reconstructed)} & \rleFull{\textbf{Reconstructed}} &  Newton +\newline custom solvers \\
\bottomrule
\end{tabularx}
\par\vspace{4pt}
\footnotesize
\rleFull{Full match}
\qquad
\rlePartial{Partial match}
\qquad
\rleNone{Outside criterion}
\endgroup
\end{table*}

\paragraph{Tabletop Task Evaluation.}
Tabletop setups facilitate rapid evaluation and standardized comparisons across different policy architectures. Over the years, a substantial body of work has established systematic benchmarks for visuomotor and generalist manipulation policies. Early benchmarks such as Meta-World~\cite{metaworld} and RLBench~\cite{rlbench} introduced diverse manipulation suites primarily to study meta-learning and reinforcement learning. Subsequently, CALVIN~\cite{calvin} emphasized language-conditioned manipulation, while LIBERO~\cite{libero} focused on lifelong learning and knowledge transfer across objects, spatial relations, and goals. Beyond purely simulation-based learning settings, SimplerEnv~\cite{simpler} specifically investigated the sim-to-real correlation of policy performance. More recently, RoboDojo~\cite{robodojo} highlighted complex bimanual manipulation with a real-world evaluation service. While these efforts have significantly advanced task diversity, complexity, and visual realism, strong performance on isolated tabletop primitives does not inherently guarantee a robot's capability to execute useful everyday or occupational tasks in the physical world.

\paragraph{Everyday Activity Evaluation.}
A complementary line of research evaluates end-to-end task completion within interactive environments that closely mirror real-world scenarios, systematically testing manipulation, navigation, and long-horizon planning simultaneously. Early work such as ALFRED~\cite{shridhar2020alfred} and VirtualHome~\cite{puig2018virtualhome} supported household interaction and multi-step activity execution, though they abstracted low-level physical dynamics into discrete, symbolic state transitions. Subsequent benchmarks, including Habitat 2.0 (HAB)~\cite{szot2021habitat}, TDW-Transport~\cite{gan2021tdwtransport}, and ManiSkill~\cite{mu2021maniskill}, incorporated continuous low-level physics and control, yet remained constrained in task scale, semantic diversity, and environmental fidelity.

The closest prior work to ours is BEHAVIOR-1K~\cite{li2023behavior}, which leveraged time-use surveys, WikiHow, and user studies to curate 1,000 everyday activities featuring mobile manipulation, articulated objects, and diverse material states. However, our benchmark shifts from BEHAVIOR-1K's focus on common human needs to an economic-value perspective on diverse occupational workflows. We reconstruct scenes from workplace photographs and videos, implement the functions of objects and devices used on the job, and use Newton~\cite{The_Newton_Contributors_Newton_GPU-accelerated_physics_2025} to simulate interactions such as liquid flow, deformation, and cutting.

\section{Benchmark Design}
\label{sec:scene_task_generation}

\begin{figure*}[t]
\centering
\includegraphics[width=\textwidth]{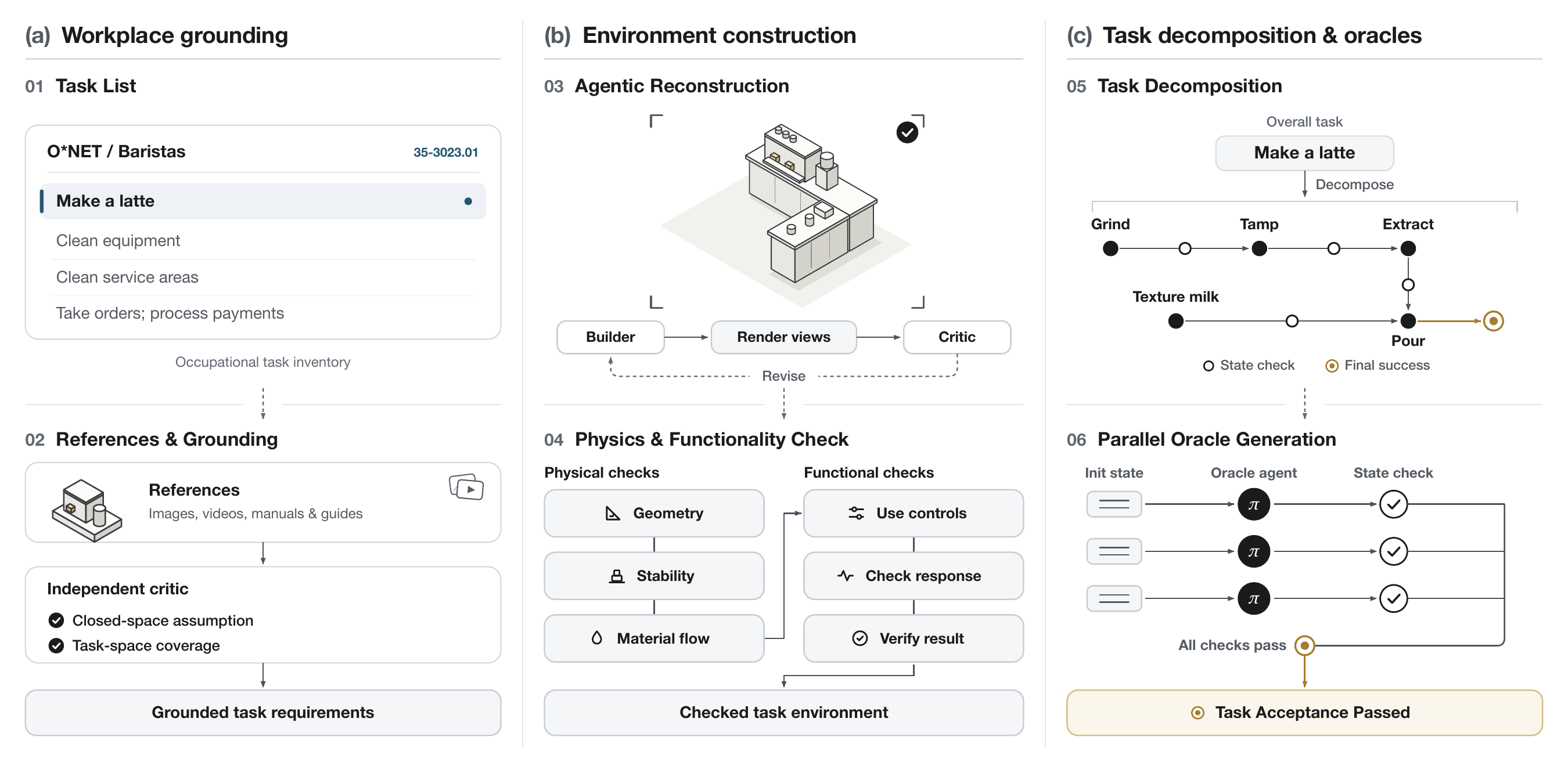}
\caption{\textbf{RLE construction pipeline.} Three stages run from left to right, with two vertically ordered parts within each stage.
\textbf{(a) Workplace grounding.} An occupational task list guides reference collection. An independent critic reviews workplace images, videos, procedures, equipment manuals, and online task guides for the closed-space assumption and task-space coverage.
\textbf{(b) Environment construction.} A builder agent reconstructs an editable workplace and revises it in response to an independent critic’s review of rendered views. Physical checks assess geometry, stability, and material flow. Functional checks exercise device controls and compare their responses with the expected behavior.
\textbf{(c) Task decomposition and oracles.} An overall task is decomposed into a directed acyclic graph (DAG) of subtasks, with state checks at dependency boundaries and a final success check. Parallel oracle runs check individual stages from prepared states. A separate continuous run with floating grippers validates the full workflow against its final acceptance conditions. The cafe plan and latte DAG are schematic examples.}
\label{fig:rle-construction}
\end{figure*}

We use occupational workflows to define tasks, reconstruct the environments they require, and verify that each workflow can be completed in simulation (Fig.~\ref{fig:rle-construction}).

\subsection{Benchmark Grounded in Real Workflows}
We ground RLE in occupational workflows rather than isolated manipulation primitives. We begin with Anthropic's robot-exposure release, whose occupational task statements are derived from O*NET 29.3~\cite{legateyang2026robots,onet}. We use its physical-task subset rated E1 or E2 as a broad candidate pool of 5,070 tasks. Anthropic's exposure scale progresses from E0 (not currently feasible), through E1/E2 (purpose-built robotic and structured human workplaces), to E3 (unstructured environments). We retain E1 and E2 because they combine demonstrated robot feasibility with the structured workplace settings targeted by RLE. We organize these candidates by workplace setting and industry to guide scene construction, then augment the concise task statements with employee manuals, recipes, device documentation, and procedural videos. Together, these sources yield workflow specifications that identify the objects and materials to manipulate, devices to operate, state dependencies to maintain, and procedural constraints to respect. Guided by GDPval's emphasis on work outcomes~\cite{gdpval}, we define each workflow by a concrete deliverable and observable acceptance conditions. Examples include preparing a beverage to an order-specific recipe, dosing a reagent under contamination constraints, and processing a parcel through scanner-guided data entry.

Using this organized candidate pool, we curate a portfolio of 100 distinct workplace scenes and select two representative task anchors for each. Selection prioritizes explicit physical actions, scene relevance, and complementary occupational activity coverage, while filtering near-duplicate tasks and applying scene-level safety and feasibility constraints. We construct 10 of these scenes. Across eight of them, we evaluate 16 complete occupational workflows and 80 independent subtasks. The subtasks also support construction validation and stage-level diagnosis. Each benchmark task specifies a complete work objective grounded in scene-specific objects and materials, device operations, procedural constraints, and independently verifiable outcomes.

\subsection{Task-Driven Real-to-Sim Reconstruction}
To meet the requirements of the target workflows, we reconstruct each workplace from images and videos, particularly footage of workers performing the tasks on site (Fig.~\ref{fig:infra}(a)). Building on recent advances in computer vision~\cite{jin2026artvip,kim2026molmospaces,deitke2023objaverse,dai2024automated,ranawaka2026simfoundry} and multimodal models, we recover the task-relevant objects, mechanisms, materials, and visual cues needed for execution, rather than reproducing appearance alone. We identify visible objects and their constituent parts, model their geometry and physical properties, and specify fixed attachments and movable joints with permitted axes and limits. For example, a door rotates about its hinge to its opening limit, whereas a cup-sealer tray extends and retracts along one axis.

We assemble the reconstructed workplace in Unreal Engine 5 and assign part-level materials to reproduce wood grain, fabric texture, ceramic and plastic finishes, glass transparency, and metal reflectivity. Rendered views are compared with the visual references, and iterative agent--critic refinement corrects task-relevant details such as labels, controls, and articulations. We also check collision geometry and joint clearances: adjacent cups may touch without interpenetrating, and a straw must enter a cup through its opening without penetrating its walls or base. We export the validated scene in Universal Scene Description (USD) format and simulate its dynamics in Newton.

\subsection{Realistic Physics and Device Functionality}
\textbf{Physical Interaction.}
We build a multiphysics framework on Newton~\cite{The_Newton_Contributors_Newton_GPU-accelerated_physics_2025} and Warp, matching solvers to the material and computational demands of workplace interactions (Fig.~\ref{fig:infra}(b)).
MuJoCo Warp's joint-coordinate dynamics~\cite{mujoco} suit articulated robots and equipment with frictional contacts.
PBF~\cite{pbf} uses positional density constraints for stable liquid flow into cups, with distinct density and viscosity for tea, syrup, and floating milk foam.
For dense collections of small objects, we use XPBD particle contacts for drink toppings and a parallel AVBD solver~\cite{avbd} for rigid ice cubes.
Newton's implicit MPM captures the accumulation, bulk yielding, and compaction of coffee grounds without resolving individual grains.
For food cutting, our explicit MLS-MPM implementation~\cite{mlsmpm} supports large deformation and material separation, including lateral reaction forces on the knife.
VBD's parallel implicit updates~\cite{vbd} handle cloth with stiff stretching forces and self-contact.
Our coupling layer reconciles contact impulses across solvers to exchange forces between materials, tools, and containers.
To reduce computation, we group particles by size to limit neighbor searches, reuse valid neighbor lists, and suspend settled contact groups until disturbed.

\textbf{Functional Devices.} Devices are implemented through pack-level runtime logic rather than as additional solver domains. Runtime hooks expose task-relevant controls and feedback, read joint, contact, and, where needed, material signals after physics updates, and update logical states, displays, consumable contents, and timestamped events. When a device has moving physical parts, Newton resolves their motion and contact while the runtime supplies the device-specific semantics. For example (Fig.~\ref{fig:infra}(c)), pressing the scanner button requests a scan of its current rendered view; a detected barcode updates the transaction and appears on the point-of-sale display.

\subsection{Task Decomposition and Oracles}
Within each reconstructed workplace, we decompose a complete work objective into stages with verifiable intermediate results, such as steaming milk to a required temperature (Fig.~\ref{fig:rle-construction}(c)). A task-generation agent uses procedural references and scene observations to specify each stage's prerequisites and measurable completion conditions. These conditions and their dependencies define whole-task acceptance and provide initial states for supplementary subtask tests. Independent review checks consistency with the intended work requirements.

To validate a complete workflow, an oracle agent controls two independently movable floating grippers in a continuous reference run. It uses privileged simulation state and completion feedback to inspect the effects of each motion and choose its next action. Success requires completing all stages in dependency order and satisfying the final acceptance conditions. Independently initialized subtasks provide supplementary parallel tests to localize failures and guide refinement of scene behavior, task conditions, or control.

\section{Experiments}

Can models complete a work order end to end when they can perform its individual steps? We evaluate complete workflows in two control modes and test individual stages from prepared starting states in agent mode. We examine which tasks models solve, how they use tools, and how much time and money they spend per attempt. A separate hardware experiment tests how well task-specific policies transfer from simulation to a physical robot.

\begin{figure}[!b]
    \centering
    \includegraphics[width=\columnwidth]{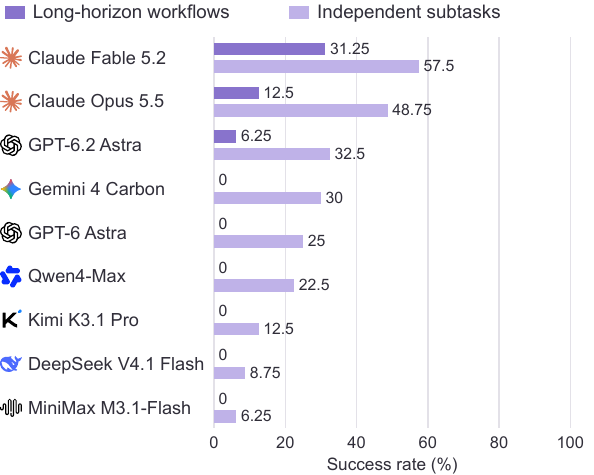}
    \caption{\textbf{Agent-mode success rates.} Each pair compares a model's success rate on 16 complete workflows with its success rate on 80 independently initialized subtasks.}
    \label{fig:model-ranking}
\end{figure}

\subsection{Evaluation Protocol}

We use two modes to vary how the model moves and observes the workspace while keeping work orders and acceptance criteria fixed. A defining feature of \textbf{agent mode} is direct control of the end effectors without the kinematic constraints imposed by the arms or lower body, while still enforcing prescribed speed limits. With two independently movable grippers and a movable camera, this mode emphasizes workflow reasoning and spatial understanding. In \textbf{embodied mode}, the model executes the same workflow with a simulated Astribot S1. It must account for how base placement shapes each arm's reachable workspace and choose grasp poses and approach paths that the arm can execute within its joint limits.

In both modes, the model receives task instructions, available manuals, head and wrist RGB-D observations, proprioception, and force/torque estimates. It commands Cartesian tool poses and gripper opening or force. Privileged scene state and verifier feedback remain hidden.

Each episode starts from a fresh initialization. Each task contributes one outcome to the success rate for its model and mode. Control runs at 25~Hz, with complete workflows limited to 1,800~s of simulated time and 36,000~s of wall-clock time; diagnostic subtasks have task-specific simulation limits and a 5,400~s wall-clock limit. Simulation advances only during physical actions. Upon submission or budget exhaustion, the final control targets are held for a default 4~s grading window that is excluded from the policy budget. An independent verifier checks required outcomes, processing history, and stability, with a final one-second release check where required.

\begin{table*}[!tp]
\centering
\caption{\textbf{Agent-mode results on 16 workflows and 80 independent subtasks.} Resource use is reported as a mean per task. We report API cost estimates from run logs or calculate them from recorded token usage using the provider’s published API rates.}
\label{tab:main-results}
\begingroup
\fontencoding{T1}\selectfont
\footnotesize
\newcommand{\RLEModel}[2]{\makebox[9pt][c]{\raisebox{-0.2\height}{\includegraphics[width=9pt,height=9pt,keepaspectratio]{brand_icons/#1.pdf}}}\hspace{2.5pt}#2}
\setlength{\tabcolsep}{1.3pt}
\renewcommand{\arraystretch}{1.16}
\begin{tabular*}{\textwidth}{@{\extracolsep{\fill}}l*{5}{r}@{\hspace{6pt}}*{5}{r}@{}}
\toprule
 & \multicolumn{5}{c}{\textbf{Long-horizon workflows}} & \multicolumn{5}{c}{\textbf{Independent subtasks}} \\
\cmidrule(lr){2-6}\cmidrule(l){7-11}
\textbf{Model} & \shortstack{Success\\(\%)} & \shortstack{Est. cost\\(USD)} & \shortstack{Tokens\\(M)} & \shortstack{Wall\\(min)} & \shortstack{Sim.\\(min)} & \shortstack{Success\\(\%)} & \shortstack{Est. cost\\(USD)} & \shortstack{Tokens\\(M)} & \shortstack{Wall\\(min)} & \shortstack{Sim.\\(min)} \\
\midrule
\RLEModel{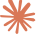}{Claude Fable 5.2} & \textbf{31.25} & 81.13 & 57.23 & 359.2 & 16.6 & \textbf{57.50} & 12.29 & 8.19 & 52.7 & 1.7 \\
\RLEModel{claude}{Claude Opus 5.5} & 12.50 & 13.39 & 30.43 & 200.0 & 13.1 & 48.75 & 3.11 & 7.06 & 46.4 & 1.8 \\
\RLEModel{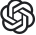}{GPT-6.2 Astra} & 6.25 & 11.92 & 22.67 & 242.5 & 9.5 & 32.50 & 1.97 & \textbf{2.98} & \textbf{36.5} & 1.5 \\
\RLEModel{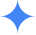}{Gemini 4 Carbon} & 0.00 & 7.37 & \textbf{3.57} & \textbf{178.8} & \textbf{3.4} & 30.00 & 7.73 & 3.73 & 84.1 & \textbf{1.2} \\
\RLEModel{openai}{GPT-6 Astra} & 0.00 & 58.76 & 32.77 & 212.8 & 5.5 & 25.00 & 8.55 & 5.23 & 52.6 & 1.7 \\
\RLEModel{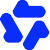}{Qwen4-Max} & 0.00 & 13.30 & 59.36 & 550.5 & 16.7 & 22.50 & 1.81 & 8.33 & 72.6 & 2.2 \\
\RLEModel{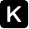}{Kimi K3.1 Pro} & 0.00 & 27.67 & 80.33 & 555.4 & 25.0 & 12.50 & 3.12 & 9.40 & 60.2 & 2.6 \\
\RLEModel{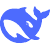}{DeepSeek V4.1 Flash} & 0.00 & 3.58 & 71.87 & 434.6 & 15.5 & 8.75 & 0.71 & 10.92 & 75.1 & 2.1 \\
\RLEModel{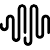}{MiniMax M3.1-Flash} & 0.00 & \textbf{2.28} & 43.18 & 404.9 & 20.4 & 6.25 & \textbf{0.45} & 7.39 & 72.0 & 2.4 \\
\bottomrule
\end{tabular*}
\endgroup
\end{table*}

\subsection{Leaderboard}

\begin{figure*}[!t]
    \centering
    \includegraphics[width=\textwidth]{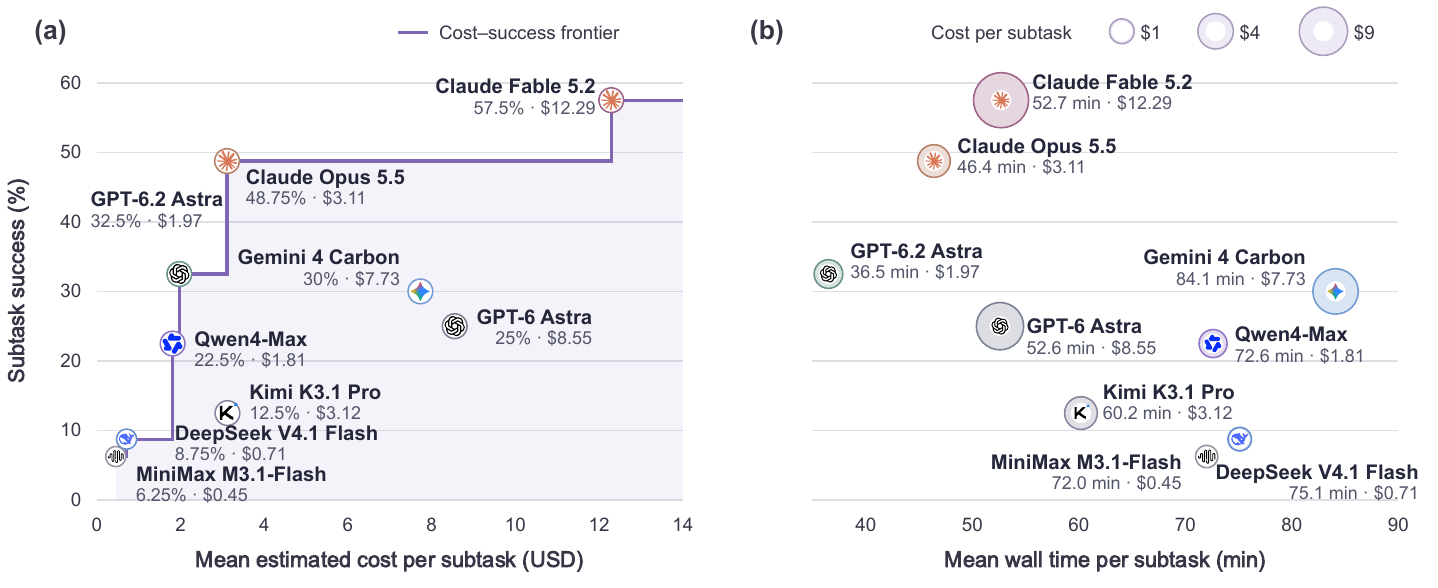}
    \caption{\textbf{Agent-mode efficiency on independent subtasks.} (a) At each cost on the horizontal axis, the frontier gives the best observed success rate among models whose mean cost per subtask is at or below that value. (b) Success rate is plotted against mean wall time per subtask. Larger circles indicate higher estimated mean cost.}
    \label{fig:subtask-efficiency}
\end{figure*}

\begin{figure}[!t]
    \centering
    \includegraphics[width=\columnwidth]{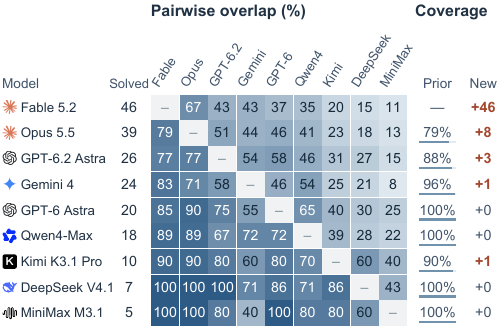}
    \caption{\textbf{Overlap in agent-mode subtask success across nine models.} Each cell gives the percentage of the row model's solved subtasks also solved by the column model. \emph{Prior} gives the percentage already solved by models higher in the table, and \emph{New} counts the remaining subtasks for that row.}
    \label{fig:subtask-overlap}
\end{figure}

The pilot evaluates 16 long-horizon workflows in agent and embodied modes and 80 independent subtasks in agent mode (Fig.~\ref{fig:model-ranking}, Table~\ref{tab:main-results}). In agent mode, the highest observed workflow success rate was 31.25\% (Claude Fable 5.2, 5/16). In embodied mode, no model completed a workflow. Fable also led on independent subtasks, solving 46 of 80 (57.5\%), followed by Claude Opus 5.5 with 39 (48.75\%). GPT-6.2 Astra solved 26 of 80 subtasks (32.5\%) and one of 16 workflows (6.25\%) in agent mode. Success on individual stages did not guarantee success on a full workflow. Gemini 4 Carbon, GPT-6 Astra, and Qwen4-Max achieved subtask success rates of 30\%, 25\%, and 22.5\%, respectively. None of the three completed a full workflow in agent mode. Each independent subtask starts with its prerequisites in place, whereas a model executing a full workflow must establish those conditions through its own actions.

\subsection{Analysis}

Fable solved seven more subtasks than Opus at nearly four times the mean estimated cost (\$12.29 versus \$3.11). Models with nearly identical costs per subtask differed substantially in both success rate and execution time (Fig.~\ref{fig:subtask-efficiency}). Claude Opus 5.5 and Kimi K3.1 Pro cost an estimated \$3.11 and \$3.12 per attempt, respectively, yet Opus solved 39 of the 80 subtasks and Kimi solved 10. Opus also used less wall time, averaging 46.4 minutes per attempt compared with 60.2 for Kimi. At a lower mean cost of \$1.81, Qwen4-Max solved 18 subtasks, placing it on the cost--success frontier despite a longer mean wall time of 72.6 minutes.

Across all nine models, 59 of 80 subtasks were solved in agent mode, 13 more than Fable solved alone (Fig.~\ref{fig:subtask-overlap}). Fable and Opus solved 31 subtasks in common, and Opus solved eight that Fable missed. GPT-6.2 Astra solved three more beyond those two models, and Gemini and Kimi added one each. The remaining 21 subtasks went unsolved.

\begin{figure}[!htb]
    \centering
    \includegraphics[width=\columnwidth]{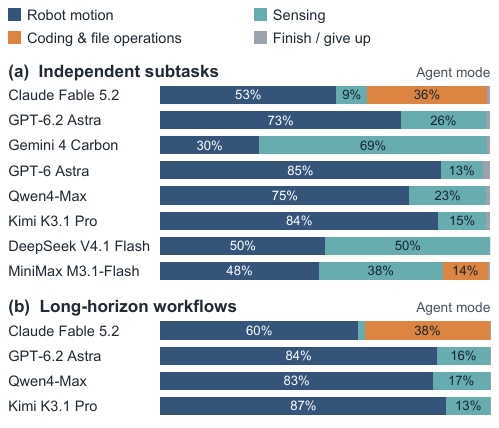}
    \caption{\textbf{Tool use in agent mode.} Each bar shows how a model distributed its tool requests across four categories. Sensing includes built-in sensing and sensor scripts. Coding and file operations include shell commands and file tools.}
    \label{fig:agent-tool-use}
\end{figure}

Robot motion accounted for 73\% of recorded agent-mode tool requests (Fig.~\ref{fig:agent-tool-use}). Claude Fable 5.2 also used coding and file operations to organize and inspect observations alongside motion and sensing. This category accounted for 36\% of its requests on independent subtasks and 38\% on long-horizon workflows.
On long-horizon workflows, GPT-6.2 Astra, Qwen4-Max, and Kimi K3.1 Pro devoted 83--87\% of their requests to robot motion and 13--17\% to sensing and issued no shell or file-tool requests in their recorded traces.
On independent subtasks, Gemini 4 Carbon devoted 69\% of its requests to sensing. MiniMax M3.1-Flash was the only model besides Fable to use coding and file operations on subtasks (14\% of its requests).

\textbf{Correcting an underfilled drink.} On the pearl black tea order (Fig.~\ref{fig:teaser}), Claude Fable 5.2 passed five of seven independent subtasks in agent mode. In the tea-pouring subtask, it stopped below the required fill level. During the full workflow, it brought the underfilled cup to the sealer, withdrew it, and added tea twice before sealing and delivering the drink. In embodied mode, the same model picked up the cup with the Astribot S1 but failed to dispense the required amounts of syrup and pearls. It never delivered a finished drink.

\subsection{Real-World Transfer}

\begin{figure*}[!t]
    \centering
    \includegraphics[width=0.78\textwidth]{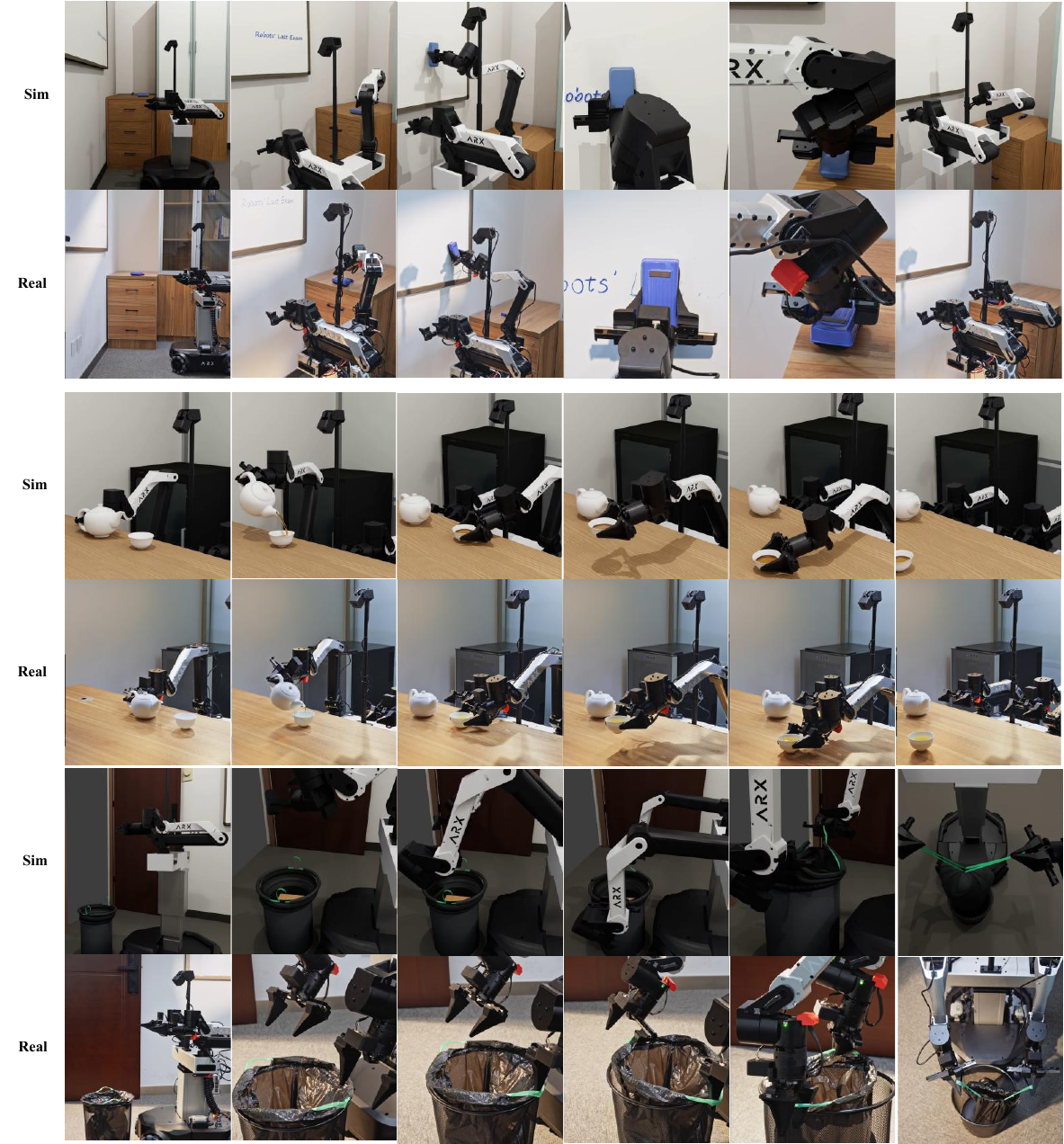}
    \caption{\textbf{Policy execution in simulation and on the physical robot.}
    From top to bottom, the three row pairs show board cleaning, water
    pouring, and trash-bag pickup. Within each pair, the upper row shows
    simulation and the lower row shows the physical robot. Frames progress
    from left to right, with each column showing a corresponding stage of
    the task.}
    \label{fig:sim2real_rollouts}
\end{figure*}

We compared how often the same task-specific policy succeeded in simulation and on a physical robot. A robot wiping a painted board, for example, can follow a similar path in both domains and still leave different amounts of paint. Here we compare task completion under matched starting conditions and a common success criterion for each task.

\subsubsection{Matching the simulated and physical setups}

All three tasks used the same ARX bimanual setup with a gripper and an Orbbec Bolt camera. The matching protocol uses the measured dimensions of the workspace and objects, a common coordinate frame for the camera and robot, and the same camera intrinsics and image preprocessing in both domains. The simulated gripper matches the physical finger geometry and opening range. Actions follow the same conventions and are subject to the physical robot's operating limits.

We selected water pouring, board cleaning, and trash-bag pickup to evaluate three distinct physical interactions on a common robot and gripper (Fig.~\ref{fig:sim2real_rollouts}). In pouring, the tilt of the source container governs liquid outflow and affects how much water reaches the target. In cleaning, sustained contact between the eraser and the board determines how much paint a stroke removes. In bag pickup, the bag deforms as the grippers close and its weight transfers from the support surface to the gripper.

\textbf{Task-specific policies.} The policy development procedure starts from a written task specification. GPT-6 Astra generates an executable Python program, which is refined using execution logs and videos from development trials in simulation. The evaluation protocol fixes the program and its perception prompts across domains. At designated stages, the program queries GPT-6 Astra with RGB-D observations for 3D motion targets. In board cleaning, for example, the first query locates the eraser center and long axis to determine the grasp pose. The second locates the outermost marks, which the program projects onto the estimated board plane to define the wiping region. Between queries, the program executes motions using inverse kinematics, speed-limited interpolation, and joint encoder feedback.

\subsubsection{Paired evaluation}

We ran each frozen policy in simulation and on the physical ARX robot from six matched starting configurations, with five hardware trials per configuration. In both domains, the policy used only observations available on the robot. We applied the same task-specific success criteria in both domains and scored the hardware trials independently.

For water pouring, we varied both container positions and the initial source volume. Success required the absolute error in the delivered volume to fall within tolerance and spillage to remain below its limit. For board cleaning, we varied the eraser's initial position and the location and extent of the marks, and assessed the paint remaining after wiping. For trash-bag pickup, we varied the bag's initial position. A lift succeeded if the bag's lowest point stayed above the specified clearance for the full hold time.

Table~\ref{tab:sim2real_results} reports the trial counts and success rates. All three policies succeeded less often on hardware, with overall success decreasing from 95.3\% in simulation to 85.6\% on the physical robot. Board cleaning had the highest success rate and bag pickup the lowest in both domains.

\begin{table}[!htbp]
    \centering
    \caption{Success rate in simulation and on the physical
    robot. Entries give successful trials out of total trials.}
    \label{tab:sim2real_results}
    \setlength{\tabcolsep}{3.5pt}
    \begin{tabular*}{\columnwidth}{@{\extracolsep{\fill}}lrr@{}}
        \toprule
        Task & Simulation & Physical robot \\
        \midrule
        Water pouring    & 98/100 (98.0\%)   & 26/30 (86.7\%) \\
        Board cleaning   & 100/100 (100.0\%) & 27/30 (90.0\%) \\
        Trash-bag pickup & 88/100 (88.0\%)   & 24/30 (80.0\%) \\
        \midrule
        \textbf{Overall} & \textbf{286/300 (95.3\%)}
                         & \textbf{77/90 (85.6\%)} \\
        \bottomrule
    \end{tabular*}
\end{table}

\section{Conclusion}
\label{sec:conclusion}
RLE aims to shift from evaluating isolated robot skills toward testing whether an agent can deliver an economically valuable result in a realistic workplace. 
We call for community contributions to expand RLE's 10 pilot scenes into a diverse \textit{Robots' World}. 
By combining realistic tasks, scenes, physics, and device functionality, RLE aims to evaluate whether agents can complete economically valuable workflows and to serve as the last exam for robots to pass before they can be widely tested and deployed in the real world.

\section*{Acknowledgments}
We thank Xiao Ma for helpful suggestions and discussions.

\newpage

{
    \small
    \bibliographystyle{ieeenat_fullname}
    \bibliography{example}

@article{dai2024automated,
  title={Automated creation of digital cousins for robust policy learning},
  author={Dai, Tianyuan and Wong, Josiah and Jiang, Yunfan and Wang, Chen and Gokmen, Cem and Zhang, Ruohan and Wu, Jiajun and Fei-Fei, Li},
  journal={arXiv preprint arXiv:2410.07408},
  year={2024}
}

@article{ranawaka2026simfoundry,
  title={Simfoundry: Modular and automated scene generation for policy learning and evaluation},
  author={Ranawaka, Nadun and Wong, Josiah and Pai, Wei-Lin and Chu, Wei-Teng and Dai, Tianyuan and Moghani, Masoud and Yin, Hang and Jiang, Yunfan and Durbano, Wesley and Huynh, Brandon and others},
  journal={arXiv preprint arXiv:2606.28276},
  year={2026}
}

@inproceedings{deitke2023objaverse,
  title={Objaverse: A universe of annotated 3d objects},
  author={Deitke, Matt and Schwenk, Dustin and Salvador, Jordi and Weihs, Luca and Michel, Oscar and VanderBilt, Eli and Schmidt, Ludwig and Ehsani, Kiana and Kembhavi, Aniruddha and Farhadi, Ali},
  booktitle={Proceedings of the IEEE/CVF conference on computer vision and pattern recognition},
  pages={13142--13153},
  year={2023}
}

@misc{legateyang2026robots,
 author = {Legate-Yang, Russell and Massenkoff, Maxim},
 title = {What work can robots do?},
 date = {2026-09-30},
 year = {2026},
 howpublished = {\url{https://www.anthropic.com/research/what-work-can-robots-do}}
}

@inproceedings{li2023behavior,
  title={Behavior-1k: A benchmark for embodied ai with 1,000 everyday activities and realistic simulation},
  author={Li, Chengshu and Zhang, Ruohan and Wong, Josiah and Gokmen, Cem and Srivastava, Sanjana and Mart{\'\i}n-Mart{\'\i}n, Roberto and Wang, Chen and Levine, Gabrael and Lingelbach, Michael and Sun, Jiankai and others},
  booktitle={Conference on Robot Learning},
  pages={80--93},
  year={2023},
  organization={PMLR}
}

@misc{The_Newton_Contributors_Newton_GPU-accelerated_physics_2025,
author = {{The Newton Contributors}},
license = {Apache-2.0},
month = apr,
title = {{Newton: GPU-accelerated physics simulation for robotics and simulation research}},howpublished = {\url{https://github.com/newton-physics/newton}},
url = {https://github.com/newton-physics/newton},
year = {2025}
}

@inproceedings{libero,
  title = {{LIBERO}: Benchmarking Knowledge Transfer for Lifelong Robot Learning},
  author = {Liu, Bo and Zhu, Yifeng and Gao, Chongkai and Feng, Yihao and Liu, Qiang and Zhu, Yuke and Stone, Peter},
  booktitle = {Advances in Neural Information Processing Systems},
  volume = {36},
  year = {2023},
  doi = {10.52202/075280-1939},
  url = {https://arxiv.org/abs/2306.03310}
}

@inproceedings{robotwin,
  title = {{RoboTwin}: Dual-Arm Robot Benchmark with Generative Digital Twins},
  author = {Mu, Yao and Chen, Tianxing and Chen, Zanxin and Peng, Shijia and Lan, Zhiqian and Gao, Zeyu and Liang, Zhixuan and Yu, Qiaojun and Zou, Yude and Xu, Mingkun and Lin, Lunkai and Xie, Zhiqiang and Ding, Mingyu and Luo, Ping},
  booktitle = {Proceedings of the Computer Vision and Pattern Recognition Conference (CVPR)},
  pages = {27649--27660},
  year = {2025},
  url = {https://openaccess.thecvf.com/content/CVPR2025/papers/Mu_RoboTwin_Dual-Arm_Robot_Benchmark_with_Generative_Digital_Twins_CVPR_2025_paper.pdf}
}

@article{robodojo,
  title = {{RoboDojo}: A Unified Sim-and-Real Benchmark for Comprehensive Evaluation of Generalist Robot Manipulation Policies},
  author = {Chen, Tianxing and Chen, Yue and Li, Zixuan and Tang, Junyuan and Su, Kailun and Lu, Haoran and Wan, Weijie and Chen, Baijun and Liu, Songling and Yan, Haowen and Su, Honghao and Dou, Zhiyang and Wang, Kaixuan and Zhang, Dandan and Liu, Yunze and Qin, Yan and Liang, Qiwei and Wu, Qiwei and Lin, Zijian and Lin, Wenwei and Wang, Yuran and He, Minghua and Wu, Tianshu and Wu, Ruihai and Zhou, Jingquan and Lei, Kai-Chong and Yu, Haibao and Ji, Yuanfeng and Jin, Weiyang and Lin, Guanyu and Li, Xiaofan and Xiong, Qi and Xu, Renjing and Li, Zhongyu and Chai, Wenhao and Xie, Enze and Wang, Ziwei and Mu, Yao and Dong, Hao and Matusik, Wojciech and Ding, Mingyu and Ding, Wenbo and Luo, Ping and Tomizuka, Masayoshi},
  journal = {arXiv preprint arXiv:2607.04434},
  year = {2026},
  doi = {10.48550/arXiv.2607.04434},
  url = {https://arxiv.org/abs/2607.04434}
}

@inproceedings{robocasa365,
  title = {{RoboCasa365}: A Large-Scale Simulation Framework for Training and Benchmarking Generalist Robots},
  author = {Nasiriany, Soroush and Nasiriany, Sep and Maddukuri, Abhiram and Zhu, Yuke},
  booktitle = {International Conference on Learning Representations},
  year = {2026},
  url = {https://proceedings.iclr.cc/paper_files/paper/2026/hash/a05003fdb1e9562ab0c0a9719ea4de10-Abstract-Conference.html}
}

@article{calvin,
  title = {{CALVIN}: A Benchmark for Language-Conditioned Policy Learning for Long-Horizon Robot Manipulation Tasks},
  author = {Mees, Oier and Hermann, Lukas and Rosete-Beas, Erick and Burgard, Wolfram},
  journal = {IEEE Robotics and Automation Letters},
  volume = {7},
  number = {3},
  pages = {7327--7334},
  year = {2022},
  url = {https://github.com/mees/calvin}
}

@article{rlbench,
  title = {{RLBench}: The Robot Learning Benchmark \& Learning Environment},
  author = {James, Stephen and Ma, Zicong and Arrojo, David Rovick and Davison, Andrew J.},
  journal = {IEEE Robotics and Automation Letters},
  volume = {5},
  number = {2},
  pages = {3019--3026},
  year = {2020},
  url = {https://arxiv.org/abs/1909.12271}
}

@inproceedings{metaworld,
  title = {{Meta-World}: A Benchmark and Evaluation for Multi-Task and Meta Reinforcement Learning},
  author = {Yu, Tianhe and Quillen, Deirdre and He, Zhanpeng and Julian, Ryan and Hausman, Karol and Finn, Chelsea and Levine, Sergey},
  booktitle = {Proceedings of the Conference on Robot Learning},
  series = {Proceedings of Machine Learning Research},
  volume = {100},
  pages = {1094--1100},
  publisher = {PMLR},
  year = {2020},
  url = {https://proceedings.mlr.press/v100/yu20a.html}
}

@inproceedings{simpler,
  title = {Evaluating Real-World Robot Manipulation Policies in Simulation},
  author = {Li, Xuanlin and Hsu, Kyle and Gu, Jiayuan and Mees, Oier and Pertsch, Karl and Walke, Homer Rich and Fu, Chuyuan and Lunawat, Ishikaa and Sieh, Isabel and Kirmani, Sean and Levine, Sergey and Wu, Jiajun and Finn, Chelsea and Su, Hao and Vuong, Quan and Xiao, Ted},
  booktitle = {Proceedings of The 8th Conference on Robot Learning},
  series = {Proceedings of Machine Learning Research},
  volume = {270},
  pages = {3705--3728},
  publisher = {PMLR},
  year = {2025},
  url = {https://proceedings.mlr.press/v270/li25c.html}
}

@article{pi07,
  title = {{$\pi_{0.7}$}: a Steerable Generalist Robotic Foundation Model with Emergent Capabilities},
  author = {{Physical Intelligence} and Ai, Bo and Amin, Ali and Aniceto, Raichelle and Balakrishna, Ashwin and Balke, Greg and Black, Kevin and Bokinsky, George and Cao, Shihao and Charbonnier, Thomas and Choudhary, Vedant and Collins, Foster and Conley, Ken and Connors, Grace and Darpinian, James and Dhabalia, Karan and Dhaka, Maitrayee and DiCarlo, Jared and Driess, Danny and Equi, Michael and Esmail, Adnan and Fang, Yunhao and Finn, Chelsea and Glossop, Catherine and Godden, Thomas and Goryachev, Ivan and Groom, Lachlan and Habeeb, Haroun and Hancock, Hunter and Hausman, Karol and Hussein, Gashon and Hwang, Victor and Ichter, Brian and Jacobsen, Connor and Jakubczak, Szymon and Jen, Rowan and Jones, Tim and Kammerer, Gregg and Katz, Ben and Ke, Liyiming and Khadikov, Mairbek and Kuchi, Chandra and Lamb, Marinda and LeBlanc, Devin and LeCount, Brendon and Levine, Sergey and Li, Xinyu and Li-Bell, Adrian and Lialin, Vladislav and Liang, Zhonglin and Lim, Wallace and Lu, Yao and Luo, Enyu and Mano, Vishnu and Marwaha, Nandan and Mongush, Aikys and Murphy, Liam and Nair, Suraj and Patterson, Tyler and Pertsch, Karl and Ren, Allen Z. and Schelske, Gavin and Sharma, Charvi and Shi, Baifeng and Shi, Lucy Xiaoyang and Smith, Laura and Springenberg, Jost Tobias and Stachowicz, Kyle and Stoeckle, Will and Tang, Jiaming and Tanner, Jimmy and Tekeste, Shalom and Torne, Marcel and Vedder, Kyle and Vuong, Quan and Walling, Anna and Wang, Haohuan and Wang, Jason and Wang, XuDong and Whalen, Chris and Whitmore, Samuel and Williams, Blake and Xu, Charles and Yoo, Sukwon and Yu, Lili and Zhang, Wuming and Zhang, Zhuoyang and Zhilinsky, Ury},
  journal = {arXiv preprint arXiv:2604.15483},
  year = {2026},
  doi = {10.48550/arXiv.2604.15483},
  url = {https://arxiv.org/abs/2604.15483}
}

@article{gen15,
  title = {{GEN-1.5}: Embodied Foundation Models are One-Shot Learners},
  author = {{Generalist Team}},
  journal = {Generalist AI Blog},
  year = {2026},
  month = aug,
  url = {https://generalistai.com/blog/gen-1.5},
  note = {Research blog post, August 19, 2026}
}

@misc{dream1,
  title = {Zero-Shot to New Robots: Introducing {Dream-1}},
  author = {{Dream Labs Team}},
  year = {2026},
  month = oct,
  howpublished = {\url{https://dreamlabs.ai/research/dream-1/}},
  url = {https://dreamlabs.ai/research/dream-1/},
  note = {Research blog post}
}

@misc{onet,
  author = {{National Center for O*NET Development}},
  title = {{O*NET OnLine}},
  howpublished = {\url{https://www.onetonline.org/}},
  note = {Accessed: October 26, 2026}
}

@misc{gpt6astra,
  author = {{OpenAI}},
  title = {{GPT-6 Astra}: A New Generation of Intelligence},
  year = {2026},
  howpublished = {\url{https://openai.com/index/gpt-6-astra/}},
  url = {https://openai.com/index/gpt-6-astra/},
  note = {Official model announcement. Accessed: October 26, 2026}
}

@misc{opus55,
  author = {{Anthropic}},
  title = {Introducing {Claude Opus 5.5}},
  year = {2026},
  month = sep,
  howpublished = {\url{https://www.anthropic.com/claude-opus-5-5}},
  url = {https://www.anthropic.com/claude-opus-5-5},
  note = {Official model announcement. Accessed: October 26, 2026}
}

@article{vbd,
  title = {Vertex Block Descent},
  author = {Chen, Anka He and Liu, Ziheng and Yang, Yin and Yuksel, Cem},
  journal = {ACM Transactions on Graphics},
  year = {2024},
  doi = {10.1145/3658179},
  url = {https://arxiv.org/abs/2403.06321}
}

@article{pbf,
  title = {Position Based Fluids},
  author = {Macklin, Miles and M{\"u}ller, Matthias},
  journal = {ACM Transactions on Graphics},
  volume = {32},
  number = {4},
  year = {2013},
  doi = {10.1145/2461912.2461984},
  url = {https://mmacklin.com/pbf_sig_preprint.pdf}
}

@inproceedings{mujoco,
  title = {{MuJoCo}: A Physics Engine for Model-Based Control},
  author = {Todorov, Emanuel and Erez, Tom and Tassa, Yuval},
  booktitle = {IEEE/RSJ International Conference on Intelligent Robots and Systems},
  pages = {5026--5033},
  year = {2012},
  doi = {10.1109/IROS.2012.6386109}
}

@article{mlsmpm,
  title = {A Moving Least Squares Material Point Method with Displacement Discontinuity and Two-Way Rigid Body Coupling},
  author = {Hu, Yuanming and Fang, Yu and Ge, Ziheng and Qu, Ziyin and Zhu, Yixin and Pradhana, Andre and Jiang, Chenfanfu},
  journal = {ACM Transactions on Graphics},
  volume = {37},
  number = {4},
  pages = {146:1--146:14},
  year = {2018},
  doi = {10.1145/3197517.3201293}
}

@article{avbd,
  title = {Augmented Vertex Block Descent},
  author = {Giles, Chris and Diaz, Elie and Yuksel, Cem},
  journal = {ACM Transactions on Graphics},
  volume = {44},
  number = {4},
  year = {2025},
  doi = {10.1145/3731195},
  url = {https://graphics.cs.utah.edu/research/projects/avbd/}
}

@inproceedings{jin2026artvip,
  title={Artvip: Articulated digital assets of visual realism, modular interaction, and physical fidelity for robot learning},
  author={Jin, Zhao and Che, Zhengping and Li, Tao and Zhao, Zhen and Wu, Kun and Zhang, Yuheng and Zhao, Yinuo and Liu, Zehui and Zhang, Qiang and Ju, Xiaozhu and others},
  booktitle={International Conference on Learning Representations},
  volume={2026},
  pages={75272--75301},
  year={2026}
}

@article{kim2026molmospaces,
  title={Molmospaces: A large-scale open ecosystem for robot navigation and manipulation},
  author={Kim, Yejin and Pumacay, Wilbert and Rayyan, Omar and Argus, Max and Han, Winson and VanderBilt, Eli and Salvador, Jordi and Deshpande, Abhay and Hendrix, Rose and Jauhri, Snehal and others},
  journal={arXiv preprint arXiv:2602.11337},
  year={2026}
}

@article{gdpval,
  title = {{GDPval}: Evaluating {AI} Model Performance on Real-World Economically Valuable Tasks},
  author = {Tejal Patwardhan and Rachel Dias and Elizabeth Proehl
    and Grace Kim and Michele Wang and Olivia Watkins
    and Sim{\'o}n Posada Fishman and Marwan Aljubeh and Phoebe Thacker
    and Laurance Fauconnet and Natalie S. Kim and Patrick Chao
    and Samuel Miserendino and Gildas Chabot and David Li
    and Michael Sharman and Alexandra Barr and Amelia Glaese
    and Jerry Tworek},
  journal = {arXiv preprint arXiv:2510.04374},
  year = {2025},
  doi = {10.48550/arXiv.2510.04374},
  url = {https://arxiv.org/abs/2510.04374}
}

@inproceedings{shridhar2020alfred,
  title = {{ALFRED}: A Benchmark for Interpreting Grounded Instructions for Everyday Tasks},
  author = {Shridhar, Mohit and Thomason, Jesse and Gordon, Daniel and Bisk, Yonatan and Han, Winson and Mottaghi, Roozbeh and Zettlemoyer, Luke and Fox, Dieter},
  booktitle = {Proceedings of the IEEE/CVF Conference on Computer Vision and Pattern Recognition (CVPR)},
  pages = {10740--10749},
  year = {2020},
  url = {https://openaccess.thecvf.com/content_CVPR_2020/html/Shridhar_ALFRED_A_Benchmark_for_Interpreting_Grounded_Instructions_for_Everyday_Tasks_CVPR_2020_paper.html}
}

@inproceedings{puig2018virtualhome,
  title = {{VirtualHome}: Simulating Household Activities via Programs},
  author = {Puig, Xavier and Ra, Kevin and Boben, Marko and Li, Jiaman and Wang, Tingwu and Fidler, Sanja and Torralba, Antonio},
  booktitle = {Proceedings of the IEEE Conference on Computer Vision and Pattern Recognition (CVPR)},
  pages = {8494--8502},
  year = {2018},
  url = {https://arxiv.org/abs/1806.07011}
}

@inproceedings{szot2021habitat,
  title = {{Habitat 2.0}: Training Home Assistants to Rearrange their Habitat},
  author = {Szot, Andrew and Clegg, Alex and Undersander, Eric and Wijmans, Erik and Zhao, Yili and Turner, John and Maestre, Noah and Mukadam, Mustafa and Chaplot, Devendra and Maksymets, Oleksandr and Gokaslan, Aaron and Vondrus, Vladimir and Dharur, Sameer and Meier, Franziska and Galuba, Wojciech and Chang, Angel and Kira, Zsolt and Koltun, Vladlen and Malik, Jitendra and Savva, Manolis and Batra, Dhruv},
  booktitle = {Advances in Neural Information Processing Systems},
  volume = {34},
  year = {2021},
  url = {https://arxiv.org/abs/2106.14405}
}

@article{gan2021tdwtransport,
  title = {The {ThreeDWorld Transport Challenge}: A Visually Guided Task-and-Motion Planning Benchmark for Physically Realistic Embodied {AI}},
  author = {Gan, Chuang and Zhou, Siyuan and Schwartz, Jeremy and Alter, Seth and Bhandwaldar, Abhishek and Gutfreund, Dan and Yamins, Daniel L. K. and DiCarlo, James J. and McDermott, Josh and Torralba, Antonio and Tenenbaum, Joshua B.},
  journal = {arXiv preprint arXiv:2103.14025},
  year = {2021},
  url = {https://arxiv.org/abs/2103.14025}
}

@inproceedings{mu2021maniskill,
  title = {{ManiSkill}: Generalizable Manipulation Skill Benchmark with Large-Scale Demonstrations},
  author = {Mu, Tongzhou and Ling, Zhan and Xiang, Fanbo and Yang, Derek and Li, Xuanlin and Tao, Stone and Huang, Zhiao and Jia, Zhiwei and Su, Hao},
  booktitle = {Proceedings of the Neural Information Processing Systems Track on Datasets and Benchmarks},
  volume = {1},
  year = {2021},
  url = {https://arxiv.org/abs/2107.14483}
}
}

\end{document}